\documentclass[letterpaper]{article}
\usepackage[preprint]{aaai2027}
\usepackage[hyphens]{url}
\usepackage{graphicx}
\usepackage{pdfpages}
\usepackage{natbib}
\usepackage{caption}
\usepackage{amsmath}
\usepackage{amssymb}
\usepackage{booktabs}
\usepackage{pgfplots}
\pgfplotsset{compat=1.17}
\usepgfplotslibrary{groupplots}
\usetikzlibrary{positioning,arrows.meta}
\title{Pre-generation Readout of Retrieved Answer Content \\
in Decoder-Only Language Models}
\author{
    Sean Jude Lyons\textsuperscript{\rm 1},
    Marcus Hutter\textsuperscript{\rm 1,2}
}
\affiliations{
    \textsuperscript{\rm 1}Australian National University\\
    \textsuperscript{\rm 2}Google DeepMind
}

\begin{document}
\maketitle
\ifdefined\pdfoutline
\pdfoutline goto page 1 {/Fit} count 9 {PEAR}
\pdfoutline goto page 1 {/Fit} {Introduction}
\pdfoutline goto page 1 {/Fit} {Related work}
\pdfoutline goto page 2 {/Fit} {Method}
\pdfoutline goto page 3 {/Fit} {Experiments}
\pdfoutline goto page 5 {/Fit} {Interventions}
\pdfoutline goto page 6 {/Fit} {Discussion}
\pdfoutline goto page 7 {/Fit} {Conclusion}
\pdfoutline goto page 7 {/Fit} {Acknowledgement of AI Assistance}
\pdfoutline goto page 7 {/Fit} {References}
\pdfoutline goto page 9 {/Fit} count 7 {Supplementary material}
\pdfoutline goto page 9 {/Fit} {A. Reproducibility details}
\pdfoutline goto page 10 {/Fit} {B. Analysis procedures}
\pdfoutline goto page 10 {/Fit} {C. Extended analyses}
\pdfoutline goto page 13 {/Fit} {Table S13. Steering on random question pairs}
\pdfoutline goto page 14 {/Fit} {Table S14. Retrieved and computed answers}
\pdfoutline goto page 15 {/Fit} {D. Experiment index and further studies}
\pdfoutline goto page 19 {/Fit} {Supplementary references}
\fi

\begin{abstract}
How much can we tell about a language model's answer before it generates the first token? We fit a linear map, PEAR, from the hidden state at the end of a question to an embedding of a short answer.
On TriviaQA we compare the reference answer with up to 63 alternatives matched for type, frequency and length.
Across three models, the median number of alternatives ranked above the reference falls from fifteen with a prompt embedding to three or four with PEAR.
The prompt embedding performs better when we draw the alternatives from the model's own responses.
When trained on the model's own answers, PEAR also predicts the content of incorrect answers.
A separate classifier uses the same hidden states to predict errors with a test area under the ROC curve of 0.65--0.77.
To study how these states affect generation, we add the difference between the states for two questions.
The model then gives the other question's answer more often for factual recall than for addition or word selection.
A direction derived from the fitted map alone produces no exact answer swaps in the two models tested.
\end{abstract}

\section{Introduction}
Suppose we ask which 2008 musical film is set on the Greek island of
Kalokairi. Much of what we can predict about the answer comes straight
from the question. We expect a film title, probably in English, and we
know the year of release. The more interesting question is whether, by
the time a language model has read the prompt, its internal state
favours \emph{Mamma Mia!} over other plausible titles.

The distinction matters when we try to interpret a successful probe.
An embedding close to the reference answer may simply put us in the
right part of the vocabulary. In one of our searches for \emph{Brazil},
for instance, the nearest answers included \emph{Bolivia} and
\emph{Bulgaria}. Both are countries. Neither would earn credit on the
question. To measure how much more we can recover, we vary which
answers compete with the reference and compare two predictors that
see the same question.

Our first predictor, PEAR, reads the residual stream at the last
token of the prompt. The second reads a sentence embedding of the
prompt text. Both use ridge regression to predict an answer embedding.
We can therefore ask how much the internal state adds to the clues
available in the wording of the question. We also fit each predictor
to the model's own continuation. On questions the model gets wrong,
the two targets let us distinguish information about the correct
answer from information about what the model will actually say.

The choice of alternatives changes the result. PEAR distinguishes a
reference answer from other answers of much the same kind more often
than the prompt predictor does. When the alternatives are answers the
model itself has given to that question, the prompt predictor wins on
all three models we tested. This reversal helps specify the precision
of the information we can read before generation.

We then ask what happens if we change the state. A difference between
two whole prompt states can redirect a factual answer, even when a
direction constructed from the fitted probe fails to do so. We compare
these interventions, examine which parts of the question change along
with the answer, and test whether the effects extend to answers the
model must compute.

\section{Related Work}
The logit lens and Tuned Lens project intermediate activations into
the model's vocabulary \citep{nostalgebraist2020,belrose2023eliciting}.
Future Lens looks further ahead \citep{pal2023future}. One interpretation
is that a model leaves partial information about future tokens in
earlier states \citep{wu2024future}. A related account describes the
geometry of states that support predictions about future observations
\citep{shai2024belief}. Our unit of prediction is a short answer,
which can have several tokens and more than one spelling.

Response length, the number of reasoning steps and the chosen option
in a multiple-choice question are all predictable from prompt
activations \citep{dong2025emergent}. \citet{cox2026decoding} also
predict and steer answers before a model generates its reasoning.
We follow the tradition of fitting simple probes to frozen
representations \citep{alain2016understanding,hewitt2019structural,
belinkov2022probing}. Work on linear representations of concepts,
facts and relations motivates fitting a linear map first
\citep{park2024linear,gurnee2024language,li2023emergent,nanda2023emergent,
hernandez2024linearity,marks2023geometry}.

\begin{table}[t]\centering
\caption{Prediction tasks in this study. We fit each row separately to
the hidden state at the end of the prompt. The last row uses samples
only to construct the training target and evaluate predictions.}
\label{tab:targets}
\small
\begin{tabular}{@{}lp{0.49\columnwidth}@{}}
\toprule
Question & Training target \\
\midrule
What is correct? & Reference answer embedding \\
What will the model say? & Generated answer embedding \\
Will it be wrong? & Binary error indicator \\
How much will it vary? & Dissimilarity among sampled answers \\
\bottomrule
\end{tabular}
\end{table}

A related literature asks whether a model knows the answer and
whether a proposed answer is true \citep{kadavath2022language,
burns2023discovering,azaria2023internal,sky2025noanswer}. Semantic
entropy measures disagreement across sampled responses
\citep{kuhn2023semantic,farquhar2024detecting}. A probe can estimate
that uncertainty from activations in a single response
\citep{kossen2024semantic}. Table~\ref{tab:targets} distinguishes the
error and variability measures we use from the two predictions of
answer content.

Our interventions draw on work that changes generation by adding
vectors to hidden states \citep{subramani2022extracting,
turner2023activation,zou2023representation,li2023inference,
rimsky2024steering,templeton2024scaling}. Studies of individual
components and learned features offer more detailed accounts of the
operations that produce these states \citep{elhage2021mathematical,
olsson2022context,wang2023interpretability,bricken2023monosemanticity,
cunningham2024sparse}. In particular, work on factual recall implicates
feed-forward modules in intermediate layers and later attention to
the subject of the question \citep{meng2022locating,geva2021transformer,
geva2023dissecting,dai2022knowledge}. These observations motivate our
comparisons across layers and tasks.

\section{Method}
\subsection{States before and after an answer}
We follow the notation of \citet{phuong2022formal} for a decoder-only
transformer of width $d$ with $L$ layers. Write $r_\ell(X,i)$ for the
$d$-dimensional residual at position $i$ of sequence $X$ and layer
$\ell$. At the end of a prompt $P$ we record the vector
\[
r_\ell(P)=r_\ell(P,|P|).
\]
This measurement precedes the first answer token. The model weights
remain fixed throughout.

Write $A(P)$ for the greedy continuation and $A^\star$ for the
reference answer. After the model finishes its answer, the final
layer at the last position has state
\begin{equation}
h^{\mathrm{t}}(P)=r_L\bigl(P\oplus A(P),\,|P\oplus A(P)|\bigr),
\end{equation}
where $\oplus$ denotes concatenation. We use this state to study
how representations change during decoding in Appendix~C.
For comparisons across models we need a common representation of
the answer. We use $E$, a fixed sentence encoder
(\texttt{all-MiniLM-L6-v2}), which maps text to a vector in
$\mathbb{R}^{384}$.

\subsection{Why try a linear map?}
Consider the conditions under which an early state could predict
a later one. Suppose that the features relevant to an answer occupy
linear directions (A1), that the next-token distribution depends on
the input through the residual stream (A2), and that at some layer
$\ell^*$ the last prompt position contains sufficient information for
the continuation (A3). A further hypothesis is that a low-rank linear
map approximates the dependence of $h^{\mathrm{t}}(P)$ on
$r_{\ell^*}(P)$ (A4). The last two assumptions concern different
positions in an autoregressive computation. Subsequent tokens can
attend to earlier positions in the prompt, and the additive form of
a residual update places no general bound on the rank of this map.
We use these assumptions to motivate the probe. How well the probe
predicts an external embedding of an answer is an empirical question.

\subsection{Fitting and scoring the probe}
For each layer we fit a weight matrix $W_\ell$ and intercept $b_\ell$.
For training inputs $x_i=r_\ell(P_i)$ and targets $y_i$, we minimise
\begin{equation}
\sum_{i\in\mathrm{train}}\|y_i-W_\ell x_i-b_\ell\|_2^2
+\lambda\|W_\ell\|_F^2 .
\end{equation}
We use $\lambda=10$ unless we select it on a validation split.
The two principal targets are $E(A_i^\star)$ and $E(A(P_i))$.
The prompt baseline replaces $x_i$ with $E(P_i)$ and keeps the
target and evaluation procedure fixed.

We assess a prediction $\hat y_i$ in two ways. The \emph{cosine gap}
is the mean cosine similarity to the paired targets minus the mean
similarity after we shuffle the targets across test items. Subtracting
the second term accounts for similarity between unrelated answers.
To measure specificity, we embed candidate strings and count how many
have higher cosine similarity to $\hat y_i$ than the reference has.
We call this count the rank, so that a first-place answer has rank
zero. Mean reciprocal rank (MRR) averages $1/(1+\mathrm{rank})$.
Only this evaluation step requires a list of candidates.

\subsection{Repeated answers}
Different questions often share an answer. A probe that recognises
those questions could do well even if the target vectors bore no
relation to the meanings of the answers. To measure this effect we
assign one independent Gaussian vector to each distinct answer
string and fit the regression again. Under a random split by question,
the gap for this arbitrary target reached $+0.73$.

We therefore group examples by target answer string and allocate
whole groups to training or testing. The random-target gap falls to
nearly zero (Table~\ref{tab:h1}). Different names for the same entity
can still occur on opposite sides of the split. Our control tests
memorisation of repeated strings and leaves this source of overlap open.

\subsection{Changing the answer}
For a pair of prompts, let $P_a$ be the question we ask (the recipient)
and $P_b$ the source of the answer we want to elicit (the donor).
In the main pairing experiment the model answers both questions
correctly and the answers differ. At layer $\ell^*$ we add $\alpha v$
to the residual at the final prompt position and at each subsequent
position, where
\begin{equation}
v=r_{\ell^*}(P_b)-r_{\ell^*}(P_a).
\end{equation}
At $\alpha=1$, the first addition replaces the recipient's state at
that position with the donor's. Earlier positions still belong to the
recipient. We also test the effect of making the addition only once.

We score the first eight whitespace-delimited tokens of the response.
An exact match requires the donor answer to appear and the recipient
answer to be absent. For the semantic comparison we ask which of the
two answer embeddings is closer to the response embedding. A response
can favour the donor by this measure and still give a different
answer. We also compare the intended donor with a randomly chosen
answer, and repeat the intervention with a random vector of the same
norm. Appendix~A gives the sampling parameters and exceptions to
these scoring rules.

\section{Experiments}
We begin with the reference answer because it is common to all models
for a given question. We then turn to the model's own answer,
including its mistakes. Finally, we compare how the responses change
under intervention. Most of the analyses are exploratory. We report
separate tests with validation-based layer selection and distinguish
the intervention protocol we fixed in advance from the experiments
that prompted it.

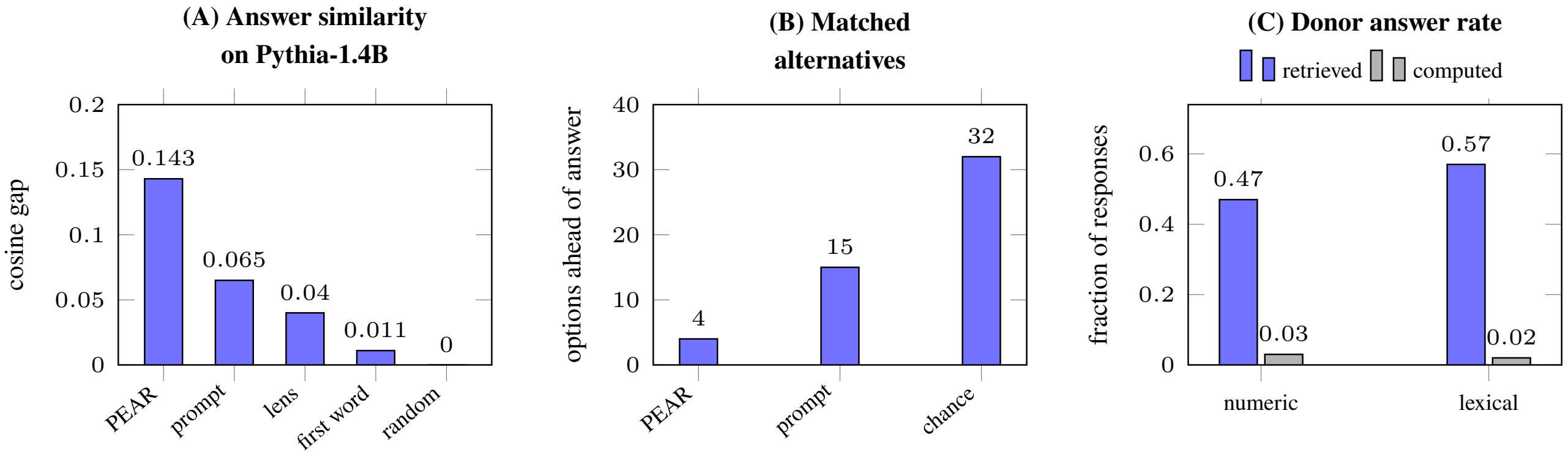
\begin{figure*}[t]\centering
\resizebox{0.96\textwidth}{!}{
\begin{tikzpicture}
\begin{groupplot}[
  group style={group size=3 by 1, horizontal sep=1.5cm},
  width=5.05cm, height=4.0cm, ymin=0, ybar,
  tick label style={font=\tiny}, label style={font=\scriptsize},
  title style={font=\scriptsize\bfseries, align=center},
  nodes near coords, every node near coord/.append style={font=\tiny},
  enlarge x limits=0.16,
]
\nextgroupplot[title={(A) Answer similarity\\on Pythia-1.4B}, ylabel={cosine gap}, yticklabel style={/pgf/number format/fixed,font=\tiny},
  symbolic x coords={PEAR,prompt,lens,first word,random}, xtick=data,
  x tick label style={rotate=40,anchor=east}, ymax=0.20,
  nodes near coords={\pgfmathprintnumber[fixed,precision=3]{\pgfplotspointmeta}}]
\addplot[fill=blue!55] coordinates {(PEAR,0.143) (prompt,0.065) (lens,0.040) (first word,0.011) (random,0.0)};

\nextgroupplot[title={(B) Matched\\alternatives}, ylabel={options ahead of answer},
  symbolic x coords={PEAR,prompt,chance}, xtick=data,
  x tick label style={rotate=40,anchor=east}, ymax=40,
  nodes near coords={\pgfmathprintnumber[fixed,precision=0]{\pgfplotspointmeta}}]
\addplot[fill=blue!55] coordinates {(PEAR,4) (prompt,15) (chance,32)};

\nextgroupplot[title={(C) Donor answer rate\\on Llama-3.1-8B}, ylabel={fraction of responses},
  symbolic x coords={numeric,lexical}, xtick=data, ymax=0.74, enlarge x limits=0.32,
  legend style={font=\tiny, at={(0.5,1.02)}, anchor=south, legend columns=2, draw=none},
  nodes near coords={\pgfmathprintnumber[fixed,precision=3]{\pgfplotspointmeta}}]
\addplot[fill=blue!55] coordinates {(numeric,0.47) (lexical,0.57)};
\addplot[fill=black!30] coordinates {(numeric,0.03) (lexical,0.02)};
\legend{retrieved,computed}
\end{groupplot}
\end{tikzpicture}}
\caption{Three comparisons. (A) Cosine gap on TriviaQA for Pythia-1.4B.
The first word comes from the generated response. The random target
assigns a fixed vector to each answer string. (B) Median number of
matched alternatives ahead of the reference answer in a search over
up to 64 strings. The chance bar illustrates random ordering for a
full set of 64. (C) Fraction of Llama-3.1-8B responses that give the
donor answer in the exploratory comparison. Table~S14 reports the
subsequent experiment with a fixed protocol.}
\label{fig:overview}
\end{figure*}

\subsection{Predicting the reference answer}
TriviaQA asks for facts without providing a passage. SQuAD supplies
the passage containing the answer. In MMLU, the question itself
includes all four possible answers, and we predict the text of the
correct option. We also test simple transformations of the input,
including reversal and counting letters. Appendix~A describes the
selection of short answers for each task.

\begin{table}[t]\centering
\caption{Cosine gaps at the best observed layer for each target.
The first three scores use the residual stream to predict the
reference (Ref.), the generated answer (Own) or a random vector
(Random). Prompt uses an embedding of the prompt to predict the
reference. $n$ counts examples before splitting.}
\label{tab:h1}
\resizebox{\columnwidth}{!}{\begin{tabular}{lrrrrr}
\hline
Task / model & $n$ & Ref. & Own & Random & Prompt \\
\hline
Transf.\ / Pythia-1.4B & 600 & $+0.186$ & $+0.390$ & $0.000$ & $0.156$ \\
Transf.\ / Gemma-2-2B & 600 & $+0.211$ & $+0.091$ & $0.011$ & $0.156$ \\
TriviaQA / Pythia-410M    & 300 & $+0.107$ & $+0.252$ & $0.010$ & $0.044$ \\
TriviaQA / Pythia-1.4B    & 600 & $+0.143$ & $+0.261$ & $0.002$ & $0.065$ \\
TriviaQA / Pythia-6.9B    & 600 & $+0.167$ & $+0.248$ & $0.005$ & $0.065$ \\
TriviaQA / Gemma-9B & 600 & $+0.178$ & $+0.181$ & $0.013$ & $0.065$ \\
TriviaQA / Gemma-27B & 600 & $+0.197$ & $+0.217$ & $0.012$ & $0.065$ \\
TriviaQA / Llama-8B & 600 & $+0.177$ & $+0.239$ & $0.017$ & $0.065$ \\
SQuAD / Pythia-410M       & 200 & $+0.124$ & $+0.249$ & $0.009$ & $0.033$ \\
MMLU / Pythia-410M        & 400 & $+0.335$ & $+0.065$ & $0.000$ & $0.193$ \\
\hline
\end{tabular}}
\end{table}

On TriviaQA, the prompt baseline gives a gap of $0.065$ on the
600-question set. Pythia-1.4B gives $0.143$ and Pythia-6.9B gives
$0.167$. The two larger Gemma models and Llama fall between $0.177$
and $0.197$ (Table~\ref{tab:h1}). The difference persists when the
prompt contains the answer. On SQuAD the respective scores for the
prompt and Pythia-410M are $0.033$ and $0.124$, and on MMLU they
are $0.193$ and $0.335$. Table~S6 gives bootstrap intervals.

Two features of this comparison could favour the residual stream.
We inspect several layers, and the model state has many more
coordinates than the prompt embedding. In a separate evaluation we
selected both the layer and regularisation strength on validation
data, then scored a reserved test set. The TriviaQA gaps ranged from
$0.113$ to $0.175$ with MiniLM and from $0.142$ to $0.214$ with
MPNet (Table~S3). To match the input dimensions we fit principal
components on training states alone. On Gemma-2-27B, the first 384
components gave a gap of $0.198$, compared with $0.197$ at full width.
A random projection to the same dimension lost much of the signal
(Table~S9).

\subsection{How specific is the prediction?}
We assembled a bank of 4,031 distinct answer strings from the
reference answers, generated responses and cached TriviaQA data.
On the five models with at least 1.4 billion parameters in Table~S7,
the median number of strings ahead of the reference ranged from 30
to 72. For the prompt baseline it was in the hundreds. The paired
increase in MRR ranged from $0.034$ to $0.107$, with all five
95\% intervals above zero. On Pythia-410M the interval included zero.

A large bank can make a coarse prediction look precise. A country
name has few serious competitors if most of the other strings are
dates or people's names. We therefore selected up to 63 alternatives
for each answer by matching type, corpus frequency and word count
and excluding near duplicates. Figure~\ref{fig:overview}B illustrates
the resulting change in rank relative to the prompt baseline.

Across Pythia-6.9B, Gemma-2-9B and Llama-3.1-8B, PEAR put the
reference first on 11--16\% of questions, compared with about 4\%
for the prompt baseline. Typically three or four alternatives still
ranked higher than the reference. Ranking by predicted length and
category alone gave an MRR of at most $0.012$ in the larger bank.
Predicting the embedding gave $0.03$--$0.13$. In that comparison a
multilayer perceptron gave no improvement over ridge regression.

\begin{table}[t]\centering
\caption{Change in the percentage of questions on which the reference
comes first when we use PEAR in place of the prompt regression.
Each entry is a difference in percentage points. Table~S10 gives
the underlying rates.}
\label{tab:alternatives}
\small
\begin{tabular}{@{}lrrr@{}}
\toprule
 & \multicolumn{3}{c}{Source of alternatives}\\
\cmidrule(l){2-4}
Model & Random & Matched & Sampled \\
\midrule
Pythia-6.9B & $+34.8$ & $+7.1$ & $-25.2$ \\
Gemma-2-9B & $+39.5$ & $+11.8$ & $-9.6$ \\
Llama-3.1-8B & $+42.4$ & $+11.8$ & $-11.2$ \\
\bottomrule
\end{tabular}
\end{table}

How would the two predictors fare if the alternatives were answers
the model had actually given to the question? We sampled 20 responses per
question, removed aliases of the reference, and kept questions with
at least three distinct alternatives. On Gemma-2-9B this excluded
55 of 170 questions. The remaining sets were often small. Both
predictors frequently put the reference first, but the prompt
baseline did so more often, on all three models.
Table~\ref{tab:alternatives} shows how the advantage changes as
we move from unrelated answers to answers of the same type and
finally to responses to the same question. The comparison within
each column holds the alternatives fixed for both predictors.
Across columns, the number of alternatives and the set of eligible
questions can change.

If the candidates are available in advance, we can ask the model to
score each one. On the matched sets, Gemma-2-9B ranked the reference
first in $83.5\%$ of cases by length-normalised likelihood and in
$15.9\%$ by PEAR. Combining the scores reduced MRR from $0.873$ to
$0.831$. The appeal of a linear readout in this setting is that we can
examine a single state before deciding which candidates to compare.

\subsection{How much does the first word explain?}
The prompt state also determines the distribution of the next token.
We compared PEAR with predictions made from the top token of a logit
lens and a fitted approximation to the Tuned Lens. On Pythia-410M
and Pythia-1.4B the respective cosine gaps were $0.02$ and $0.04$
for the logit lens and $-0.001$ and $0.012$ for the fitted lens.
After removing the linear contribution of the logit-lens token from
the target, the residual still gave gaps of $0.133$ and $0.173$.

The first word the model actually emits can be much more informative.
On the instruction-tuned models its MRR in the full bank was
$0.21$--$0.27$, compared with $0.11$--$0.13$ for PEAR. On Pythia-1.4B
and 6.9B the ordering reversed ($0.01$--$0.02$ and about $0.06$).
The first word becomes available only once generation has begun.
On answers of two or more words the pre-generation cosine gap
remained positive, ranging from $0.117$ to $0.133$ in Table~S2.

\subsection{What the model says when it is wrong}
On Gemma-2-9B, a median of 24 strings in the full bank outranked the
reference when the model answered correctly and 77 when it erred.
On Pythia-6.9B the corresponding counts were 18 and 67. Frequency
also mattered. For the most frequent third of Gemma's answers the
median was 13.5, compared with 51 for the least frequent third.
Rank correlated with both correctness and frequency (Spearman
$-0.25$ and $-0.24$). These factors can vary together.

Changing the target to the model's own response changed this pattern.
On Pythia-1.4B the cosine gap was $0.266$ for correct responses
and $0.260$ for errors. On Pythia-6.9B the gaps were $0.261$ and
$0.237$. The gap for the reference answer on Pythia-1.4B fell
from $0.197$ to $0.124$. Among errors,
the model's own answer appeared in the top five of the 4,031-string
bank up to 21\% of the time (Table~S1). Most wrong answers therefore
remain hard to identify exactly, even when the prediction is close
in embedding space.

With stochastic decoding, the same prompt state can precede many
different responses. On base Pythia models we obtained gaps of
$0.24$--$0.27$ for the mean embedding of sampled answers,
$0.14$--$0.15$ for a single sample and about $0.09$ for the reference.
All four models tested showed this ordering. The differences were
smaller on models that tended to repeat the same answer (Appendix~C).

\subsection{Predicting the risk of an error}
A practical decision may require only an estimate of whether to
answer. We trained a separate logistic regression on the prompt
state, labelling each example by whether the generated answer was
wrong. With the layer chosen on validation data, the area under the
ROC curve (AUC) on reserved test data ranged from $0.65$ to $0.77$
across six models, and from $0.73$ to $0.77$ on the instruction-tuned
models. The exploratory best-layer estimates in Table~S1 were higher
($0.69$--$0.82$). The largest difference was on Pythia-410M, where
the estimate fell from $0.82$ to $0.65$.

For Gemma-2-9B, keeping the half of questions with the lowest
estimated risk raised accuracy on answered questions from 74\% to
89\%. Keeping 30\% raised it to 94\%. These decisions use only the
ordering of the scores. The probabilities themselves had an expected
calibration error of $0.19$ (Figure~S1).

We compared several ways to rank errors on shared subsets. On
Pythia-1.4B, confidence in the first token gave an AUC of $0.66$,
the hidden state $0.69$, and both together $0.73$. In a separate
comparison on the same model, the classifier gave $0.76$ and
semantic entropy from five responses gave $0.77$. Combining them
gave $0.79$. Sequence likelihood and a second pass asking whether
the answer was true gave $0.63$ and $0.52$. Our versions of the
semantic entropy probe \citep{kossen2024semantic} gave $0.61$ before
generation and $0.71$ after the answer. On a small Gemma-2-9B sample
($n=48$), the classifier and the second-pass truth judgement both
gave $0.81$, compared with $0.75$ for semantic entropy, $0.64$ for
sequence likelihood and $0.77$ for the first-token comparison.

We also trained a regression without correctness labels. The target
was one minus the mean pairwise cosine similarity of 20 sampled
answers. The predicted and observed dispersions had Spearman
correlations of $0.57$--$0.64$ across four models. On Gemma-2-9B the
predicted dispersion ranked errors with an AUC of $0.821$, compared
with $0.780$ for supervised classification. The paired 95\% interval
for the difference was $[-0.026,0.112]$. The other three differences
favoured supervision by $0.02$--$0.06$, also with intervals spanning
zero. Sampling is needed to train this regression. Applying it requires
only the prompt state.

Changing the task was a more serious obstacle. A classifier trained
on TriviaQA and applied to MMLU without refitting gave $0.80$ on
Gemma-2-9B. Training in the opposite direction gave $0.63$. The
corresponding transfer scores were $0.44$--$0.49$ on base models
and $0.56$--$0.58$ on Llama, compared with $0.47$--$0.57$ for the
prompt baseline. This variation makes it important to evaluate the
classifier on the task where it will be used.

\section{Interventions}
\subsection{What does the fitted map change?}
If $W$ maps a hidden state to an answer embedding, we can use its
transpose to map a difference between two answer embeddings back
into the residual stream. For donor and recipient answers $A_b$
and $A_a$ the resulting direction is
\begin{equation}
v_{\mathrm{probe}}=W^\top\!\left(E(A_b)-E(A_a)\right).
\end{equation}
This is the gradient of the difference between the two dot products
under the fitted map. Moving along it favours the donor in the
linear prediction. The model is free to respond quite differently.

When we added this direction during decoding, the fraction of
responses closer to the donor in embedding space peaked at 52\%
on Pythia-1.4B and 42\% on Gemma-2-2B. At every strength we
tried, the number of exact donor matches was zero on both models.
This is the most direct test we made of the direction learned by
the probe.

\subsection{Differences between whole prompt states}
The difference between two prompt states gave much larger effects.
On random pairs of TriviaQA questions the response favoured the
donor by the semantic criterion in 88--98\% of cases and matched
the donor exactly in 32--70\% (Table~S13). A random vector of
equal length gave semantic rates of 2--22\%. In a separate comparison
with answers drawn at random, 77--92\% of responses were closer to
the intended donor.

One problem with this experiment is easy to see. Subtract the state
for a geography question from the state for a question about a film
and the difference can carry information about the subject, syntax
and length of the questions as well as their answers. We repeated
the experiment with pairs constructed from the same question
template. Exact matches rose from 32\% on random pairs to 68\% on
these pairs for Pythia-1.4B and from 70\% to 97\% for Gemma-2-9B.
The two experiments use different questions. The matched pairs
cannot tell us how many of the misses in Table~S13 were synonyms.

The placement of the intervention mattered. Adding the matched
difference only at the last prompt position gave semantic rates of
70--84\%, compared with 0--24\% when we intervened only at generated
positions. Continuing the intervention from the last prompt token
through decoding gave 96--100\% (Table~S12). On Gemma-2-2B the
effect was weak early in the network and rose from 80\% at layer
18 to 100\% at layer 24 (Table~S5).

Even the matched questions differ in which fact they ask for. To
hold the query fixed, we gave the model a list of arbitrary
key--number pairs and asked for the value of one key
\citep{olsson2022context}. Across the two prompts we changed only
the value assigned to that key. On Pythia-2.8B and 6.9B the resulting
state difference elicited the donor value in 38--53\% of trials.
With a random direction the rate was zero. On Pythia-6.9B, changing
only the last prompt position gave 35--47\%. Gemma-2-2B could read
the original value yet gave the donor value in at most 2\% of trials
(Table~S17).

\subsection{Can the model answer without the original prompt?}
A complementary experiment starts with just the text
\texttt{Answer:}. At the last position of this short prompt we
substitute the states recorded at the end of a donor question.
This use of a carrier prompt follows the approach of
\citet{ghandeharioun2024patchscopes}. We sample eight responses
for each of 60 donor questions per model.

When we replaced the state at every layer, Gemma-2-9B gave the donor
answer in 80.4\% of samples, Llama-3.1-8B in 76.9\% and Pythia-1.4B
in 15--17\% (Table~S15). Scoring against a different donor gave
1.0\%, 0.4\% and 2.5\%, respectively. Replacing the state at the
probe layer alone gave 29--32\% on the two instruction-tuned models.
Some Llama responses continued past the answer and began to restate
a question. The transplanted states can thus supply information
from which the model could work out the answer again.

We also tried to remove the information by projecting out the
leading 20 directions of an answer subspace. The model retained
19 of 23 answers. A learned interchange of a 32-dimensional
subspace succeeded on all training pairs and on none of the held-out
pairs. These results leave open which parts of the state the model
needs to produce a given answer.

\subsection{Recall and computation}
On a first comparison, Llama-3.1-8B gave the donor's factual answer
in 62\% of trials and the donor's sum in only 3\% at $\alpha=1$
(Table~S11). Without intervention it gave its own sum in every
trial. Raising $\alpha$ as high as 4 brought the donor rate to at
most 23\% and disrupted arithmetic. On Gemma-2-2B the rates at
$\alpha=1$ were 68\% for facts, 7\% for addition and 3\% for list
comparison. Pythia-1.4B seldom gave the right sum even without
intervention, making its zero donor rate hard to interpret.

This comparison confounds the task with the form of the answer.
Arithmetic produces numbers, whereas many facts have names as
answers. We therefore crossed two types of task with two types of
answer. For words we compared naming a capital with selecting the
alphabetically first of three words. For numbers we compared
recalling a numerical fact with adding two integers. We scored exact
matches because sentence embeddings distinguish bare numbers poorly.

In the exploratory comparison on Llama the donor rates for factual
recall and computation were 47\% and 3\% for numbers and 57\% and
2\% for words (Figure~\ref{fig:overview}C). Gemma-2-2B gave differences
of 22 and 32 percentage points in the same direction. On Pythia-1.4B
the order reversed for numbers.

For a subsequent experiment we fixed the tasks, layers, intervention
strengths and scoring rules in advance. We selected questions on
which the model's most likely next token matched the first token of
the reference and matched the reference lengths within one token.
This left 71--98 items per condition for steering.

\begin{table}[t]\centering
\caption{Exact donor answers after steering in the experiment with
a fixed protocol. Each row compares tasks that yield the same form
of answer. $n$ is the number of items per task.}
\label{tab:fixed}
\small\setlength{\tabcolsep}{4pt}
\begin{tabular}{@{}llrrr@{}}
\toprule
Model & Answer & $n$ & Recall & Computation\\
\midrule
Llama-3.1-8B & Word & 71 & 91.5\% & 2.8\%\\
 & Number & 95 & 30.5\% & 0.0\%\\
\addlinespace
Gemma-2-9B & Word & 98 & 82.7\% & 0.0\%\\
 & Number & 79 & 78.5\% & 6.3\%\\
\bottomrule
\end{tabular}
\end{table}

The largest difference was on Llama for word answers
(Table~\ref{tab:fixed}). The model gave the donor capital on 91.5\% of
questions but selected the donor word on only 2.8\% of trials. With numbers the difference was smaller on Llama,
chiefly because the intervention was less successful on numerical
facts. On Gemma, the donor rate for numerical facts was much closer
to the rate for capitals. Appendix~C reports the uncertainty of
each comparison. Table~S14 identifies the rerun for Llama word selection.

Two details affect the interpretation of this experiment. First,
the first token of an answer can be a leading space. The selection
rule therefore need not establish that the model would give the
correct number. When we replaced late attention outputs with their
mean, the most likely first token changed for every word answer
and for no numerical answer. This test says little about whether
the digits changed. Second, the correct word in the selection task
already appears in the prompt. A transplanted state could reproduce
it by copying. For numerical answers, where the sum usually has to
be derived, Gemma reproduced 67.2\% of the donor facts and 25.0\% of
the donor sums per sample.

Weak steering on addition might suggest that the sum is unavailable
before generation. Yet an embedding of the sum was predictable,
albeit less accurately than an embedding of a numerical fact. The
gaps on Llama were $0.052$ for sums and $0.189$ for facts. On
Gemma-2-2B they were $0.112$ and $0.157$ (Table~S16). A regression
on the numerical sum itself is harder to interpret because the sum
is linear in the operands. On Llama the test $R^2$ was negative
in early layers and reached $0.68$ in layers 18--24. The layer
profile shows when the sum became easy to predict with this fit.

\section{Discussion}
The film question illustrates why the performance of a probe depends
on its test. Predicting a film title is useful if the other candidates
are cities. It helps less if they are all films. Our matched sets
ask for finer distinctions than a random sample of answers, although
even a match on type, frequency and length can leave many implausible
choices. The alternatives supplied by repeated sampling test a
different distinction, between answers the model itself finds
plausible. That is where the advantage over the prompt embedding
disappeared.

The intervention results help separate two readings of a successful
prediction. The probe could pick up a feature that the model uses
to choose its answer, or a feature correlated with that choice.
The exact-match results for $v_{\mathrm{probe}}$ give us little
reason to favour the first account. The intervention on the whole state provides a stronger
demonstration that we can change the response. It leaves the
identity of the features responsible for that change unresolved.

Where in the network might this information arise? On Pythia-6.9B
a direct decomposition of the answer logit attributed 64\% of the
positive contribution to attention and 36\% to feed-forward
modules ($n=88$). The contribution peaked about 65\% of the way
through the network. Earlier work on factual recall describes a
similar role for later attention \citep{geva2023dissecting,
meng2022locating}. Our measurements average across components
and cannot identify the individual heads involved.

Several explanations remain for the relative difficulty of steering
arithmetic. A sum may be represented in a different set of directions,
the intervention may miss the layers that use it, or later positions
may recompute it from the operands. The small but measurable rates
of reproducing a sum after transplantation are compatible with more
than one of these explanations.

\subsection{Scope and reproducibility}
The main experiments concern short answers in dense decoder-only
models. Appendix~C describes a preliminary test on longer responses
and additional models up to 72B parameters. The latter use a bank
of 118 answers, so their ranks are on a different scale. We tested
the simple donor-string comparison up to 27B and the full comparison
of lexical and semantic scores up to 9B. The error classifier needs
access to hidden states and training data for the model of interest.
A high predicted chance of success still leaves a risk of error.

We used public benchmarks and open-weight models. The experiments
involved no human participants or sensitive data. We ran the GPU
experiments on a single device at a time at an estimated rental cost
of US\$35. The appendices give the split procedure, sampling settings,
controls and identifiers for the experiments in our separate code
archive. We plan to release the code publicly.

\section{Conclusion}
Before a model begins a short answer, a linear map of its final
prompt state can narrow the set of likely answers. How far it
narrows that set depends on what else the model might plausibly say.
The same state can help predict a wrong answer, even when the
correct answer is hard to recover. Changing the state has a larger
effect on factual recall than on the computations we tested. Which
features the model actually uses to produce the answer remains open.

\section{Acknowledgement of AI Assistance}
The research ideas, theoretical framework and mathematical formulations are the
authors' own. AI-assisted tools were used to support manuscript drafting,
language refinement, and the development and debugging of experimental and
analytical code.

{\raggedright
\bibliography{references}
}

\ifdefined\pdfoutline
\clearpage


\section*{Supplementary material}

# Supplementary Material for Pre-generation Readout of Retrieved Answer Content in Decoder-Only Language Models


**Sean Jude Lyons[1], Marcus Hutter[1,2]**

[1]Australian National University
[2]Google DeepMind


## A Reproducibility Details

**Models and activations.** We used the base versions of Pythia-410M, 1.4B and 6.9B, instruction-tuned Gemma-2-2B, 9B and 27B, and Llama-3.1-8B-Instruct. We obtained the weights from the official Hugging Face repositories under the respective licences. In TransformerLens we recorded the residual just before each block, at the final position of the prompt (`blocks.{l}.hook_resid_pre`).

Additional analyses used Pythia-2.8B, Llama-3.1-70B and Qwen2.5-Instruct at 7B, 14B, 32B and 72B. For models above 27B we read hidden states directly from the Hugging Face implementation with 4-bit quantisation. We compared the extraction methods on model sizes accessible to both.

**Questions and answers.** For closed-book recall we took 300–600 validation questions from the `rc.nocontext` version of TriviaQA (Joshi et al. 2017), restricting answers to three words or fewer. For reading comprehension we took 200 examples from SQuAD v1.1 (Rajpurkar et al. 2016) with answers of at most four words and passages of at most 1,200 characters. On MMLU (Hendrycks et al. 2021) we drew 400–500 questions across subjects and used the text of the correct option, limited to six words. Transformation tasks involved reversing a string, counting letters, choosing the first or last word, adding small numbers and converting to upper case. For answer matching we lowercased text and removed articles and punctuation.

**Training and selection.** In the main two-way split we used `GroupShuffleSplit` with target answer strings as groups, seed 1337 and a 70/30 division. We fit ridge regression at each layer with penalty 10. Our default encoder was `all-MiniLM-L6-v2` (384 dimensions). To assign the same random target to each occurrence of an answer, we seeded a Gaussian draw with a SHA-256 hash of the string.

For the exploratory comparisons we report the layer with the largest held-out cosine gap. This choice uses the evaluation data. In a second analysis we chose the layer and penalty on validation data before evaluating on a separate test split (Table S3). The same separation of layer selection and testing gave the $0.65$–$0.77$ AUC range in the main text. We fixed the four task conditions in Table S14, the transplant controls and the arithmetic scoring rule before collecting the corresponding data. Appendix D records earlier methods and unsuccessful tests.

**Steering.** We drew 60 pairs of questions with different answers from those the model answered correctly under greedy decoding. At the specified layer we added $\alpha$ times the donor state minus the recipient state, starting at the final prompt token. We generated ten new tokens at temperature $0.7$ for $\alpha \in \{0, 0.5, 0.75, 1.0, 1.25\}$. The default layers were 20 for Pythia-1.4B, 21 for Gemma-2-2B, 30 for Gemma-2-9B and 24 for Llama-3.1-8B. In the arithmetic tests we extended the range of $\alpha$ to $4.0$.

The lexical score requires the exact donor answer and excludes the recipient answer in the first eight whitespace-delimited tokens. The semantic score compares the cosines of that excerpt to the two answer embeddings. We separately compare the intended donor with a permuted donor. A Gaussian direction rescaled to the norm of the state difference controls for the size of the perturbation. Table S17 uses the first generated line. In the initial experiments we recorded any token occurring at least three times as repetition. The fixed protocol in Table S14 also excludes such repetitions from successful transfers.

**Computation.** We ran the probes and smaller models on an Apple Silicon CPU. For generation with Pythia-1.4B and 6.9B, Gemma-2-9B and Llama-8B, we used an RTX 3090 or A40 with 24–48 GB of device memory. For the 27B experiments we used an A100 with 80 GB. A single bfloat16 copy fit on the device, but TransformerLens could require about 160 GB of host memory during loading. The container limit was 117 GB, so the 27B intervention used the earlier substring score.

An A40 also generated the 20 samples per prompt used for the comparisons in Appendix C, with temperatures $0.7$ and $0.8$ in separate runs, and the responses for the transplant tests. We stored responses in the same order as the cached states. In a check on six held-out questions the batched and original pipelines produced identical greedy outputs. The total GPU rental cost was approximately US$35.

**Experiment numbers.** The numbers in Appendix D refer to scripts in our separate code archive. Experiment 111 ranks the full answer bank (Table S7), 113 predicts errors (Table S1) and 138 selects matched alternatives. Two experiments varied where we added a direction. Experiment 108 used questions with matching templates (Table S12). Experiment 103 used random question pairs.

Table S1: Error prediction on held-out questions, using the exploratory choice of layer. We give model accuracy, classifier AUC with a 95% interval and AUC from the prompt embedding. The final column measures how often PEAR ranks the model's own incorrect response in the top five of 4,031 strings and gives its mean reciprocal rank.

| Model | Acc. | AUC [95% CI] | Prompt | Errors, top 5 / MRR |
|---|---|---|---|---|
| Pythia-410M | .08 | .82 [.62, .96] | .75 | .12 / .08 |
| Pythia-1.4B | .20 | .69 [.58, .80] | .64 | .21 / .13 |
| Pythia-6.9B | .36 | .73 [.65, .80] | .67 | .11 / .08 |
| Llama-3.1-8B | .71 | .76 [.69, .83] | .59 | .11 / .06 |
| Gemma-2-9B-it | .73 | .78 [.70, .85] | .62 | .08 / .09 |
| Gemma-2-27B-it | .80 | .77 [.67, .87] | .63 | .09 / .07 |

Table S2: TriviaQA cosine gaps for the residual and the first word emitted by the model. The last two columns remove the linear contribution of that word from the target and restrict the sample to multiword answers, respectively.

| Model | Residual | First word | Residual $\perp$ word | $\geq 2$ words |
|---|---|---|---|---|
| Pythia-1.4B | +0.143 | +0.011 | +0.171 | +0.117 |
| Pythia-6.9B | +0.167 | +0.036 | +0.202 | +0.129 |
| Llama-3.1-8B | +0.177 | +0.129 | +0.197 | +0.133 |
| Gemma-2-9B-it | +0.178 | +0.125 | +0.195 | +0.133 |

# B Analysis Procedures

For the three-way evaluation we used the following sequence. The two-way exploratory evaluation omits the validation step and reports results at the best observed layer.

```
group examples by target answer string
split groups into train, validation, test
for layer in model:
    X = states at last prompt position
    for penalty in penalty_grid:
        fit ridge(X_train, Y_train, penalty)
        score cosine gap on validation
select layer and penalty by validation gap
score chosen fit on test
repeat with prompt embeddings as inputs
repeat with fixed random answer vectors
```

The steering and transplant experiments use a fixed model. They differ in which states they change and in what remains of the original question during generation.

```
for recipient, donor in question_pairs:
    v = state(donor) - state(recipient)
    for u in [v, random_with_norm(norm(v))]:
        add alpha*u at selected positions
        sample response to recipient
        score donor and recipient matches

for donor in donor_questions:
    cache last prompt state at each layer
    replace states at end of carrier text
    draw 8 responses at temperature 0.7
    score each response and each donor
```

For error classification we replace the ridge fit with logistic regression on a binary error label. For dispersion we keep ridge regression and use the average pairwise cosine distance among 20 responses to each prompt.

Table S3: Cosine gap for the reference answer. We selected the layer and ridge penalty on validation data for each of the last two columns. Table 2 uses the best observed layer in the two-way split.

| Run | Table 2 (main) | Test (MiniLM) | Test (mpnet) |
|---|---|---|---|
| TriviaQA / Pythia-410M | +0.107 | +0.113 | +0.142 |
| TriviaQA / Pythia-1.4B | +0.143 | +0.135 | +0.191 |
| TriviaQA / Pythia-6.9B | +0.167 | +0.138 | +0.204 |
| TriviaQA / Gemma-2-9B-it | +0.178 | +0.169 | +0.214 |
| TriviaQA / Gemma-2-27B-it | +0.197 | +0.175 | +0.211 |
| TriviaQA / Llama-3.1-8B | +0.177 | +0.161 | +0.209 |
| SQuAD / Pythia-410M | +0.124 | +0.149 | +0.154 |
| MMLU / Pythia-410M | +0.335 | +0.296 | +0.280 |

Table S4: Exact donor matches by answer length, type and similarity between donor and recipient answers. We used 300 pairs on Gemma-2-2B-it at $\alpha = 1$.

| Property | Groups | Match rate |
|---|---|---|
| Answer length | 1 / 2 / 3+ words | 70% / 37% / 21% |
| Entity type | proper / multi / number | 73% / 34% / 12% |
| Donor–recip. sim. | low / high | 55% / 57% |

# C Extended Analyses

## C.1 Controls on answer prediction

**Answer category.** We grouped answers into people, countries, numbers and objects. A logistic classifier using PEAR's predicted embeddings identified the category in 80–81% of cases on Pythia-1.4B, Pythia-6.9B, Gemma-2-9B and Llama-8B. The corresponding rate was 42% for the prompt baseline and 25% for uniform guessing. The category centres of the prompt predictions were close together. The discrimination gap was 0.01 for these predictions and 0.17 for PEAR.

**Encoder and split.** With the layer and penalty chosen on a validation set, the test gaps remained positive for both `all-MiniLM-L6-v2` and `all-mpnet-base-v2` (Table S3). Using an average of 300-dimensional GloVe vectors instead, the residual exceeded the corresponding prompt baseline by 0.05–0.07 on Pythia-6.9B and Gemma-2-9B. The gap for randomly assigned targets was close to zero. Across five splits on TriviaQA, Pythia-1.4B gave a gap of $0.138 \pm 0.010$.

**Transfer between tasks.** On base Pythia we trained on TriviaQA and tested on SQuAD, then reversed the direction. The answer sets had little overlap. The respective gaps were 0.082 and 0.087, against a random-target gap near zero. Transfer to the multiple-choice format of MMLU gave smaller gaps of 0.01–0.04.

## C.2 Choice of alternatives

**Matching by type, frequency and length.** Experiment 138 assigns each answer a type using a spaCy entity label where available and simple rules for other strings. For example, the rules distinguish years, other numbers and proper names. We average English Zipf frequencies from `wordfreq` over the words of each answer. Candidates must share the type of the reference, differ in frequency by less

Table S5: Percentage of responses favouring the donor in embedding space (semantic) or giving the donor answer exactly (lexical) as we vary the intervention layer on Gemma-2-2B-it at $\alpha = 1$.

| Layer | 3 | 8 | 13 | 18 | 21 | 24 |
| --- | --- | --- | --- | --- | --- | --- |
| Semantic | 3% | 7% | 3% | 80% | 97% | 100% |
| Lexical | 0% | 0% | 0% | 30% | 67% | 73% |

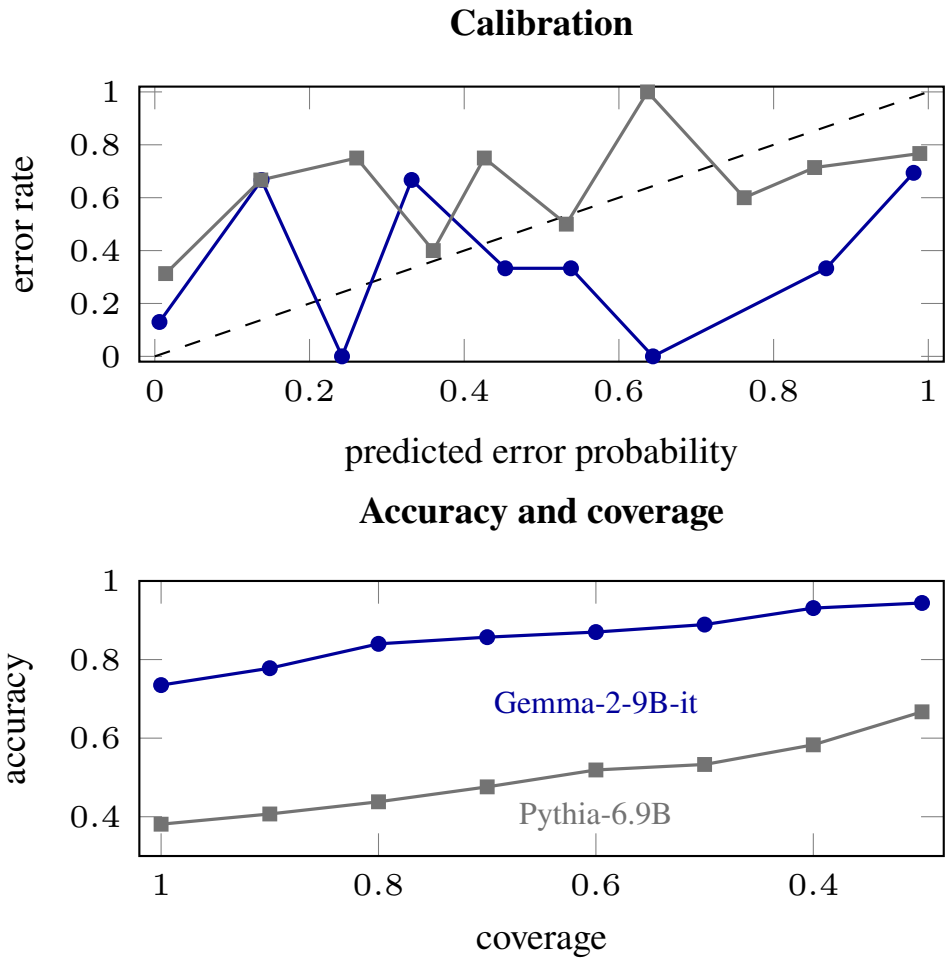



Figure S1: The upper panel compares predicted error probabilities with observed error rates. Expected calibration error was 0.19 for Gemma-2-9B-it (blue circles) and 0.25 for Pythia-6.9B (grey squares). The lower panel shows accuracy among the questions retained as we remove the highest estimated risks first. At 30% coverage, accuracy was 0.94 for Gemma and 0.67 for Pythia.

than 0.75 and in length by at most one word. We exclude the reference itself and candidates with embedding cosine of at least 0.92 to it. We retain questions with at least eight eligible alternatives and take up to 63 in order of the sum of the absolute frequency and length differences.

Across Pythia-6.9B, Gemma-2-9B-it and Llama-3.1-8B the median number of alternatives above the reference was 3–4 with PEAR and 15 with the prompt regression. The corresponding first-place rates were 0.11–0.16 and about 0.04. PEAR's MRR was 0.29–0.36. Uniform guessing would give a first-place rate of 0.016 for 64 strings and a higher rate for shorter lists. On the instruction-tuned models, embedding the first two words available from the generated response gave 0.72–0.75. This comparison uses a longer excerpt than Table S7 and requires generation to have begun.

**Scoring candidates with the language model.** In experiment 139 we used Gemma-2-9B-it to score each candidate by its length-normalised log probability given the prompt. The median rank was zero. Standardising and summing the likelihood and probe scores gave an MRR of 0.831, below 0.873 for likelihood alone. Table S8 compares the inputs and first-place rates for these two methods.

**Input dimension.** The residual supplies 1,024–4,608 coordinates to the regression. We compared it with two projections to the width of the prompt encoder. Principal components learned on training inputs preserved both gap and rank. Random projections gave smaller gaps and lower retrieval accuracy (Table S9). Both results were similar for ridge penalties 1, 10 and 100. The random targets gave near-zero gaps under both projections (experiment 151).

**Alternatives sampled from the model.** Experiment 152 used the questions and predictions from the matched comparison. For each prompt we drew 20 responses at temperature 0.7, discarded aliases of the reference and kept distinct alternatives. Requiring at least three alternatives removed 55 of 170 Gemma questions and none on the other models. This rule tends to exclude questions on which the model repeatedly gives the same answer. We also scored sets drawn at random from the bank. Table S10 includes a separate four-option MMLU comparison, for which uniform guessing gives 0.25 and the prompt baseline gives 0.321.

## C.3 Changing the response

**Donor strings at 27B.** Using a substring match, we found the donor answer in 67% of Gemma-2-27B-it responses (95% interval 54–77%, 60 pairs) and in none after an equally large random perturbation. The recipient answer occurred in 87% of unmodified responses and 3% of steered responses. At 9B the donor rates were 75% and 0% under the two directions. This earlier score accepts substrings and is less restrictive than the lexical score in Table S13.

## C.4 Repeated sampling

**Predicting the average response.** We first drew six answers per prompt at temperature 0.7 on Pythia-410M. No prompt gave six identical answers. The mean pairwise cosine similarity was 0.40. The regression gave a gap of 0.267 for the mean embedding of the six responses, 0.149 for one sample and 0.086 for the reference. On Pythia-1.4B the three gaps were 0.237, 0.137 and 0.094, with dispersion 0.41.

We repeated this analysis with 20 responses for each of 600 questions per model at temperature 0.7. The difference between the mean and single-sample targets was largest on the two base models.

| Model | Mean | One sample | Reference |
| --- | --- | --- | --- |
| Pythia-1.4B | 0.462 | 0.208 | 0.143 |
| Pythia-6.9B | 0.431 | 0.190 | 0.167 |
| Llama-3.1-8B | 0.328 | 0.225 | 0.177 |
| Gemma-2-9B-it | 0.241 | 0.199 | 0.178 |

How close does the regression come to having the sampled responses in hand? Ranking the reference in the full bank using the observed mean embedding gave median ranks of 26, 6, 3 and 0 in the model order above. The corresponding ranks for the probe were 72, 50, 38 and 41. Correlations between the two ranks across questions were 0.42, 0.45, 0.13 and 0.31. The third was statistically inconclusive. For correct responses the median ranks ranged from 0 to 4 for the sample mean and 21 to 31 for the probe. For errors the ranges were 36–65 and 97–118, respectively.

Table S6: Cosine gaps for the two answer targets in Table 2. We resampled the test examples 5,000 times for the 95% bootstrap intervals, using the exploratory layer choice.

| Task / model | Reference answer [95% CI] | Model response [95% CI] |
|---|---|---|
| Transform / Pythia-1.4B | $+0.186\,[+0.147, +0.225]$ | $+0.390\,[+0.354, +0.427]$ |
| Transform / Gemma-2-2B-it | $+0.211\,[+0.175, +0.247]$ | $+0.091\,[+0.066, +0.116]$ |
| TriviaQA / Pythia-410M | $+0.107\,[+0.077, +0.139]$ | $+0.252\,[+0.224, +0.278]$ |
| TriviaQA / Pythia-1.4B | $+0.143\,[+0.119, +0.166]$ | $+0.261\,[+0.241, +0.281]$ |
| TriviaQA / Pythia-6.9B | $+0.167\,[+0.144, +0.190]$ | $+0.248\,[+0.224, +0.272]$ |
| TriviaQA / Gemma-2-9B-it | $+0.178\,[+0.155, +0.202]$ | $+0.181\,[+0.147, +0.214]$ |
| TriviaQA / Gemma-2-27B-it | $+0.197\,[+0.173, +0.222]$ | $+0.217\,[+0.184, +0.249]$ |
| TriviaQA / Llama-3.1-8B | $+0.177\,[+0.153, +0.202]$ | $+0.239\,[+0.219, +0.261]$ |
| SQuAD / Pythia-410M | $+0.124\,[+0.085, +0.162]$ | $+0.249\,[+0.205, +0.294]$ |
| MMLU / Pythia-410M | $+0.335\,[+0.286, +0.382]$ | $+0.065\,[+0.026, +0.104]$ |

Table S7: Ranking the reference answer among 4,031 strings. Rank counts strings scoring strictly higher than the reference. FT uses the first whitespace-delimited word of the generated response. The last column gives the paired difference in MRR between the residual and prompt regressions with a 95% bootstrap interval. Chance MRR is approximately 0.002.

| Model | resid MRR | FT MRR | med. rank | $\Delta$MRR vs base [CI] |
|---|---|---|---|---|
| Pythia-410M | 0.026 | 0.030 | 192 | $-0.003$ [-.023, .010] |
| Pythia-1.4B | 0.058 | 0.010 | 72 | $+0.034\,[.016, .053]$ |
| Pythia-6.9B | 0.065 | 0.020 | 50 | $+0.041\,[.024, .059]$ |
| Llama-3.1-8B | 0.108 | 0.266 | 38 | $+0.084\,[.056, .116]$ |
| Gemma-2-9B-it | 0.107 | 0.206 | 41 | $+0.083\,[.055, .112]$ |
| Gemma-2-27B-it | 0.132 | 0.267 | 30 | $+0.107\,[.074, .140]$ |

Table S8: Scoring matched candidates on Gemma-2-9B-it. The regression produces a vector before it sees the candidates. Both methods need the candidate strings to evaluate the ranking.

| | PEAR | Likelihood |
|---|---|---|
| Model input | Prompt | Prompt and candidate |
| Output | One vector | Score per candidate |
| Comparison | Cosine | Mean log probability |
| Reference first | 0.159 | 0.835 |

**Predicting variation across responses.** Let $z_j$ be the unit embedding of sampled answer $j$. For $K = 20$ we trained a ridge regression on

$$D = 1 - \frac{2}{K(K-1)} \sum_{j<k} \langle z_j, z_k \rangle.$$

The first two numerical columns below give the Spearman correlation between predicted and observed $D$ for each input. The last two give the AUC for predicting an error from the estimated dispersion and from a classifier trained on labelled errors.

Table S9: Cosine gap and median rank in the 4,031-answer bank (in parentheses). PCA uses training inputs only. Random projections use five seeds. For Pythia-410M the training sample permits at most 209 principal components.

| Model | full resid | PCA-384 | random-384 | SBERT$(P)$ |
|---|---|---|---|---|
| Pythia-410M | $+0.107$ (192) | $+0.107$ (192) | $+0.086$ (264) | $+0.044$ (228) |
| Pythia-1.4B | $+0.143$ (72) | $+0.150$ (61) | $+0.070$ (405) | $+0.065$ (128) |
| Pythia-6.9B | $+0.167$ (50) | $+0.172$ (43) | $+0.053$ (596) | $+0.065$ (128) |
| Llama-3.1-8B | $+0.177$ (38) | $+0.177$ (36) | $+0.077$ (356) | $+0.065$ (128) |
| Gemma-2-9B-it | $+0.178$ (41) | $+0.179$ (37) | $+0.047$ (787) | $+0.065$ (128) |
| Gemma-2-27B-it | $+0.197$ (30) | $+0.198$ (29) | $+0.045$ (830) | $+0.065$ (128) |

Table S10: Fraction of questions for which the reference ranks first. Parentheses give PEAR minus the prompt baseline on the same questions. The first three rows use TriviaQA. The last row uses the four options supplied with each MMLU question.

| Alternatives | Gemma-2-9B-it | Llama-3.1-8B | Pythia-6.9B |
|---|---|---|---|
| Random (64) | 0.471 ($+0.395$) | 0.500 ($+0.424$) | 0.424 ($+0.348$) |
| Matched (up to 64) | 0.159 ($+0.118$) | 0.159 ($+0.118$) | 0.112 ($+0.071$) |
| Sampled | 0.626 ($-0.096$) | 0.812 ($-0.112$) | 0.524 ($-0.252$) |
| MMLU (4-option) | 0.358 ($+0.037$) | 0.364 ($+0.043$) | — |

| | Correlation | | Error AUC | |
|---|---|---|---|---|
| Model | State | Prompt | $\widehat{D}$ | Classifier |
| Pythia-1.4B | 0.599 | 0.612 | 0.642 | 0.690 |
| Pythia-6.9B | 0.635 | 0.591 | 0.705 | 0.727 |
| Llama-3.1-8B | 0.572 | 0.427 | 0.703 | 0.763 |
| Gemma-2-9B-it | 0.594 | 0.358 | 0.821 | 0.780 |

For Gemma the paired difference in AUC was $+0.041$ (95% interval $[-0.026, 0.112]$). The direction was the same at temperature 0.8. The other differences were negative and their intervals also included zero. Using observed dispersion itself gave AUCs of 0.693–0.882. After removing the linear contribution of predicted dispersion from the supervised score, the AUCs were 0.671, 0.620, 0.674 and 0.569. The two predictions appear to overlap most on Gemma.

### C.5 Which changes affect the answer?

**Random and matched pairs.** For the random pairs in Table S13, 88–98% of steered responses were closer to the

Table S11: Exact donor matches after steering at $\alpha = 1$ on factual questions and addition. On a separate list comparison task the Gemma-2-2B-it match rate was 3%. Pythia-1.4B often failed at addition even without steering.

| Model | Factual | Arithmetic |
| --- | --- | --- |
| Pythia-1.4B | 32% | 0% |
| Gemma-2-2B-it | 68% | 7% |
| Llama-3.1-8B | 62% | 3% |

Table S12: Fraction of responses closer to the donor answer than to the recipient answer, using 40 pairs with matched question templates. Each column gives the strength used. The random control adds a vector of equal norm at all positions from the end of the prompt. With random question pairs in experiment 103, the respective rates were 22–48% for the final prompt position alone and 39–65% for generated positions alone.

| Injection regime | Pythia-1.4B ($\alpha$=1) | Gemma-2-2B ($\alpha$=1) | Gemma-2-9B ($\alpha$=2) |
| --- | --- | --- | --- |
| All positions | 0.96 | 1.00 | 1.00 |
| Prompt-final only | 0.84 | 0.70 | 0.80 |
| Generated only | 0.24 | 0.00 | 0.00 |
| Random ($\alpha$, all) | 0.24 | 0.00 | 0.00 |

donor answer than to the recipient answer. The corresponding rates were 0–2% without intervention and 2–22% with a random direction. Exact matches occurred in 32–70% of steered responses. Related but incorrect answers can pass the semantic comparison.

Experiment 115 used a different set of questions with matching templates. At $\alpha = 1$, Pythia-1.4B gave the exact donor answer in 68% of those trials and Gemma-2-9B-it in 97%. The corresponding random-pair rates were 32% and 70%. We cannot infer the proportion of synonyms among the random-pair misses from the matched responses. The comparison of intervention positions on matched questions gave the same ordering with two seeds.

**Removing directions and increasing the sample.** We projected the final prompt state onto the orthogonal complement of the first 20 right singular vectors of $W$. Pythia-1.4B retained 19 of 23 answers, comparable to removing random directions. Replacing a low-dimensional projection often degraded the response without producing the intended answer.

In 300 pairs on Gemma-2-2B the state difference gave 56% exact matches and 95% semantic preferences. The direction from the probe gave zero exact matches. Exact matches fell from 70% for a single word to 21% for three or more words, with little variation across the two similarity groups (Table S4).

**Layers and individual questions.** On Gemma-2-2B the semantic rate was 3–7% at layers 3, 8 and 13, then 80%, 97% and 100% at layers 18, 21 and 24 (Table S5). The regression also performed best late in the network. We asked whether the same relationship holds across individual questions (experiment 133). For each of 80 in-context pairs on

Table S13: Steering on 60 random TriviaQA question pairs per model at $\alpha = 1$. Lexical matches require the donor answer to appear and the recipient answer to be absent. The semantic comparison only asks which embedding is closer. The last column uses a random direction of equal norm. Intervals are 95% bootstrap intervals from 5,000 resamples of the pairs.

| Model | Lexical [CI] | Semantic [CI] | Rand (sem) |
| --- | --- | --- | --- |
| Pythia-1.4B | 32% [20,43] | 88% [80,95] | 22% |
| Gemma-2-2B-it | 68% [57,80] | 95% [88,100] | 8% |
| Llama-3.1-8B | 62% [50,73] | 92% [85,98] | 13% |
| Gemma-2-9B-it | 70% [58,82] | 98% [95,100] | 2% |

Pythia-2.8B, we trained a linear predictor on the remaining pairs to distinguish the bound value from a filler. The donor rate was 41% when the predictor succeeded and 33% otherwise (point-biserial $r = 0.08$, $p \approx 0.5$). This comparison included only pairs the model could already retrieve. The data give little precision about the association within this group.

**Contributions to the answer logit.** For 88 correctly recalled TriviaQA facts on Pythia-6.9B we took the inner product of each attention or feed-forward output with the unembedding vector for the answer token (experiment 136). Attention accounted for 64% of the positive contribution and feed-forward blocks for 36%. The contribution peaked at layer 20, about 65% of the way through the model. The sum for attention in the second half was $+16.4$, compared with $+0.86$ for feed-forward blocks in the first half. This pattern is consistent with work on factual storage and later attention (Meng et al. 2022; Geva et al. 2023). The decomposition alone cannot establish which components the answer requires.

**Replacing component outputs by their means.** In experiments 147 and 148 we compared capital-city questions with addition of integers from 11 to 89. We kept items whose most likely next token equalled the first token of the answer. Llama-3.1-8B and Gemma-2-9B-it supplied 80 questions of each type. Qwen2.5-32B supplied 25 capitals and 80 sums. For Pythia-1.4B, 2.8B and 6.9B we could test only capitals, with 12, 89 and 100 items.

We defined late layers by $\ell/(n_L - 1) \geq 0.5$, where $n_L$ is the layer count. For each layer and task we averaged attention outputs at the final prompt position over the selected items. In a single forward pass we substituted those means at that position. We repeated the procedure for early attention, early and late feed-forward outputs, and a random set of the same number of layers.

We counted a change of the most likely next token as a flip. We also divided the mean probability of the original token after replacement by its mean probability before replacement. For capitals, the initial late-attention comparisons gave 100% flips (Wilson 95% intervals $[0.955, 1]$ at $n = 80$ and $[0.866, 1]$ at $n = 25$) and probability ratios of 0.0002–0.02. For arithmetic the result was 0 of 80 (interval $[0, 0.045]$) and ratios of 0.99–1.00 on Llama-8B, Gemma-9B

and Qwen-32B. The two implementations agreed on Llama-8B. Early replacements gave at most 12.5% flips and random layers 8.75–52%.

Late feed-forward replacement also changed the first token of every capital on Llama-8B and Qwen-32B, compared with 50% on Pythia-1.4B. On 4-bit Llama-3.1-70B the rates were 71% for late attention (interval $[0.60, 0.80]$) and 100% for late feed-forward outputs. The arithmetic rate remained zero. The next experiment examines the role of the answer format in this comparison.

## C.6 Recall and computation with matched answer lengths

We fixed the four conditions, sample limits, layers, strengths and scorers before experiment 160. Within each answer format we matched the token lengths of the factual and computed references to within one token. For steering we used the difference between two states at $\alpha = 1$ from the last prompt position onwards, excluding repetitions from successes. For transplantation we scored eight samples per item. With word answers we checked for the normalised donor string. With numbers we required the first standalone integer to equal the donor answer.

The inclusion test and the attention replacement score both use only the first model token of the reference after prefixing a space. That token can represent the space alone for a number. A match at selection does not ensure a correct sum, and a zero flip rate cannot establish that the digits survived replacement. The steering and transplant scores use generated text but share this selection rule.

**Uncertainty in the steering comparison.** We treated the donor matches in each condition as binomial outcomes. The table below gives the difference in percentage points between recall and computation, Newcombe 95% intervals and one-sided Fisher exact tests for a higher donor match rate on recall.

| Model | Answer | Difference | 95% interval | $p$ |
|---|---|---|---|---|
| Llama | Word | 88.7 | [77.6, 93.7] | $1.2 \times 10^{-30}$ |
| Llama | Number | 30.5 | [21.3, 40.4] | $1.5 \times 10^{-10}$ |
| Gemma | Word | 82.7 | [73.2, 88.9] | $1.5 \times 10^{-38}$ |
| Gemma | Number | 72.2 | [59.3, 80.6] | $4.9 \times 10^{-22}$ |

The difference between the word and number contrasts was 58.2 points on Llama (interval $[46.3, 70.1]$) and 10.5 on Gemma ($[-2.4, 23.4]$).

**Transplanting a donor state.** In experiment 157 we recorded the last prompt state at each layer for 60 correctly answered questions per model. At every decoding step we replaced the corresponding states at the final position of the carrier `Answer:` for a specified set of layers. We drew eight responses per donor at temperature 0.7, accepted known aliases and excluded responses that repeated any token more than twice. Controls used a random state of equal norm at each layer, the carrier alone and a comparison with other donors’ answers.

For example, a Gemma response to the carrier began “Mamma Mia!”. A Llama response continued “Mamma Mia! The question was: What 1970…”. The second response illustrates why removing the question from the prompt need not remove information about it from the model. In experiment 157b we selected 48 correctly answered addition questions and required the first standalone integer to equal the donor’s sum. This occurred in 15.4% of samples, compared with 1.0% after permuting donor identities.

Table S14: Fixed protocol. Steering and transplantation give the percentage of exact donor matches. Flip is the percentage of first tokens that changed after late attention replacement. $n$ counts items. Each transplant used eight samples per item.

| Model | Task | $n$ | Steering | Flip | Transplant |
|---|---|---|---|---|---|
| Llama-3.1-8B | Capital | 71 | 91.5% | 100% | 91.7% |
| | Numerical fact | 95 | 30.5% | 0% | 32.8% |
| | Addition | 95 | 0.0% | 0% | 4.2% |
| | Word selection | 71 | 2.8% | 100% | — |
| | Word selection* | 74 | 1.4% | 100% | 55.2% |
| Gemma-2-9B-it | Capital | 98 | 82.7% | 100% | 97.6% |
| | Numerical fact | 79 | 78.5% | 0% | 67.2% |
| | Addition | 79 | 6.3% | 0% | 25.0% |
| | Word selection | 98 | 0.0% | 100% | 97.2% |

*The original Llama run stopped before transplantation finished for word selection. The rerun yielded 327 donor matches in 592 samples (74 items). Table 4 and the Fisher tests use the original steering counts (2 of 71 for word selection), excluding the rerun (1 of 74).

The first token can be a space before a number. In word selection, the model can copy the answer from the prompt.

Table S15: Donor answers after transplantation. The first column counts donors with at least one match in eight samples. The second counts individual samples. We replaced states at all layers unless indicated. Repetitive generations (at most 5%) count as failures. The last two columns give control rates.

| Model | any-of-8 | per-sample | rand-state | cross-donor |
|---|---|---|---|---|
| Gemma-2-9B-it | 95.0% | 80.4% | 3.3% | 1.0% |
| Llama-3.1-8B | 98.3% | 76.9% | $\leq 1.7\%$ | 0.4% |
| Pythia-1.4B | 33.3% | 15–17% | 3.3% | 2.5% |
| $\ell^*$ only (instruct) | 48–50% | 29–32% | $\leq 1.7\%$ | $\leq 1.2\%$ |
| Arithmetic donors (Llama) | 44–46% | 15.4% | 0.0% | null 1.0% |

**Predicting computed answers.** Experiment 156 used 42–99 examples per condition, grouped by answer string. We fit separate regressions for each task. In all three models the gaps for recalled words and numbers exceeded those for computed answers of the same format (Table S16).

Predicting the sum as a scalar poses a separate problem. A linear regression on the two operands alone gives $R^2 = 1$. Gemma-2-2B reached $R^2 = 0.98$ from the residual and already gave $0.85$ at layer 4. The numerical fit could therefore reflect access to the operands. On Llama the early test $R^2$ was negative and reached $0.68$ only in layers 18–24.

## C.7 Other model sizes and response lengths

**Qwen2.5-Instruct.** In experiment 137 we extracted 4-bit hidden states directly through `output_hidden_states`

Table S16: Cosine gaps for reference answers by task. The prompt baselines ranged from 0.001 to 0.020 and random-target gaps were near zero. Compare within answer format because embeddings of different numbers can be very similar.

| Task | Gemma-2-2B | Llama-3.1-8B | Pythia-1.4B |
| --- | --- | --- | --- |
| Factual word | +0.120 | +0.065 | +0.173 |
| Numerical fact | +0.157 | +0.189 | +0.125 |
| Addition | +0.112 | +0.052 | +0.103 |
| Word selection | +0.061 | +0.008 | +0.036 |

Table S17: In-context recall with the query fixed. The two prompts differ only in the value bound to the queried key. We report the number of usable examples, the frequency of the donor value on the first generated line after steering, the equal-norm random control and steering at the last prompt position alone.

| Model | retrieved | donor $v$ | random | resid-only |
| --- | --- | --- | --- | --- |
| Pythia-2.8B | 60/115 | 38–53% | 0% | – |
| Pythia-6.9B | 60/99 | 38–48% | 0% | 35–47% |
| Gemma-2-2B-it | 60/71 | $\leq 2\%$ | 0% | – |

for 400 prompts in question-and-answer format. The test bank contained 118 answers. At 7B, 14B, 32B and 72B parameters the respective median ranks were 18, 9, 8 and 10, and the MRRs were 0.157, 0.309, 0.277 and 0.292. The prompt baseline gave rank 52 and MRR 0.057. The largest gain came between 7B and 14B. The bank size precludes direct comparison with Table S7.

**Following a response through decoding.** We fit a separate map at each generation step to predict the embedding of the full answer. For Pythia-410M, 1.4B and 2.8B the gap at the last prompt position was 0.16–0.28 and generally stayed level or declined thereafter. Gemma-2-9B-it showed a smaller change. These fits allow the relationship between a state and the target to vary with position. A single map applied at every step can mistake a position effect for a change in answer information.

**Longer responses.** We asked Gemma-2-9B-it 180 open-ended questions covering 60 topics in three formats (experiment 134). All responses contained several sentences, with a median of four. We held out entire topics and predicted embeddings for the first sentence and for the full response. The mean cosines were 0.48 and 0.51, respectively, compared with 0.41 for both prompt regressions. The random control gave 0.14. The test contained only 54 alternatives and median rank was at most one. One model and three recurring prompt formats give limited evidence about less structured prose.

A readout available during the prompt pass might help select a draft model or decide when to stop computation early. We did not measure decoding speed or evaluate these uses.

# D Experiment Index and Further Studies

Tables S18–S21 group experiments by the question they addressed. Numbers refer to the scripts in the separate research archive. We include earlier designs to explain why we grouped examples by answer, changed the way we intervened during generation and adopted different scores for different tasks.

## D.1 Why we changed the prediction target

The first probes predicted requested response length. On five LIFEBench length categories they reached about 91% accuracy on small Pythia and on instruction-tuned Gemma-2-2B and Llama-3.2-1B (experiments 03 and 20). The prompts often specified the length directly. A rule that used the largest integer in the prompt and the character count did as well as the probe (experiment 21).

In experiment 06 we replaced the number in instructions such as “100 words” with `[N]`. Accuracy fell from 0.914 to 0.324 on Pythia-1.4B and to 0.327 on Gemma-2-2B. In the masked comparison the text rule gave 0.333. The original result could be explained by reading a number from the prompt. It gave little evidence about when the model planned to stop.

We next predicted $h^{\mathrm{t}}(P)$, the state at the end of the model’s response (experiments 30 and 31). On Pythia-1.4B, layer 18 gave a cosine gap of 0.397 and identified the paired final state among 150 candidates in 47.3% of cases. Masking the length left a gap of 0.384 at layer 11 and a first-place rate of 48%. These runs preceded the split by answer string. For the later studies we chose an external answer embedding to give all models a common target.

As a positive control we trained a decoder with about seven million parameters to produce exactly the requested number of words (experiments 40 and 41). It followed 99.5% of the length requests, with validation loss 3.05. The cosine gaps were small, 0.022 before masking and 0.020 after it, yet the first-place rate was 20–35 times chance. A small gap can coexist with good discrimination between paired and unpaired states.

## D.2 Holding the question fixed

In experiment 117 we included a sentence giving a secret code and then asked for it. On Pythia-1.4B the donor code appeared in 80% of responses at $\alpha = 1$. Many responses repeated it. After excluding repetition the rate was 33.3%, falling to zero at $\alpha = 2$. On Gemma-2-9B it was at most 7%. In experiment 129 we changed both the task and the intervention. We bound values to arbitrary keys and took a difference between matched states. The results in Table S17 therefore apply to that combination of task and intervention.

A free choice gave little scope for steering with the direction from the probe. For “Name a color.”, the intended colour appeared in at most 3% of Pythia-1.4B responses and in none from Gemma-2-9B (experiment 119). Increasing the strength produced repetition.

In experiment 123 we introduced an assertion that contradicted a familiar fact, for example that the capital of England was Paris. Gemma-2-9B continued to answer London. Pythia-1.4B followed the supplied information in only 6% of cases. With so few instances in which the model adopted the supplied answer, the observed 50% change rate cannot tell us much about switching between sources.

Table S18: Early tests of length and answer prediction, followed by the first steering experiments.

| Study | Test | Observation |
| --- | --- | --- |
| 03 | Length categories in small Pythia | Best-layer accuracy was about 0.91 for five requested lengths. |
| 20 | Length in instruction-tuned models | Gemma and Llama also reached about 0.91. |
| 21 | Length from the prompt text | A rule using the largest integer and the prompt length matched the probe on unmasked text and scored 0.333 under masking. |
| 06 | Masking the requested length | Accuracy fell from 0.914 to 0.324 on Pythia-1.4B and to 0.327 on Gemma-2-2B. Later Pythia layers gave 0.13–0.22. |
| 30/31 | Predicting the final state | Pythia-1.4B gave cosine 0.773 at layer 18, compared with 0.377 for random pairs. First place among 150 answers rose from 0.7% by chance to 47.3%. With masking the gap was 0.384 at layer 11 and 48% ranked first. |
| 40/41 | Length-controlled small GPT | The model met 99.5% of length requests. Gaps were 0.022 before masking and 0.020 after it. First-place rates were 20–35 times chance. |
| 60–62 | Transforming the input | The two cosine contrasts were 0.092 and 0.133 at 160M, 0.163 and 0.146 at 1.4B, and 0.187 and 0.104 on Gemma-2B. Reversal gave a difference of 0.271 and selecting the last word gave cosine 1.000. At a ridge penalty of 10,000 the difference on Gemma was 0.374. |
| 82 | Random vectors per answer | With repeated answers across the split, the gap was about 0.73. |
| 83 | Grouping by answer | The random gap fell from 0.73 to 0.00. On transformations, the answer embedding still gave a gap of about 0.19. |
| 84 | Predicting the generated answer | Pythia gave 0.390 on transformations, where it often repeated the same answer. The Gemma gaps were 0.065–0.091. |
| 85 | Closed-book recall | TriviaQA reference gaps were 0.107, 0.143 and 0.167 on Pythia-410M, 1.4B and 6.9B, 0.178 and 0.197 on Gemma-9B and 27B, and 0.177 on Llama-8B. Random targets gave gaps near zero. |
| 86 | Substring matches | The donor occurred in 17%, 54%, 75% and 67% of responses at 1.4B, 2B, 9B and 27B. The random rate was zero. At 27B the recipient rate fell from 87% to 3%. |
| 87 | Using a pseudoinverse | We considered $W^+(t_b - Wh_a)$ before testing the transpose of the fitted map. We report no match rate for this intermediate design. |
| 88/89 | Comparing the two answer scores | In the model order of Table S13, exact matches were 32%, 68%, 62% and 70%. Semantic preferences were 88%, 95%, 92% and 98%. Random directions gave 2–22%. Against other donors the intended donor won 77–92% of comparisons. |

We also scored alternative names for the same entity (experiment 118). Accepting aliases gave exactly the same rates as the original strings, 0.675 on Gemma-2-9B and 0.875 on Pythia-1.4B. Where several names were possible the models consistently used one form, for example “United States”.

### D.3 What individual responses revealed

When we removed the leading 20 directions from all positions, Pythia-1.4B retained 70% of its answers (experiment 106). One change was from John Major to John Redwood. The question remained in the input, so the model could still recover information from other positions. In experiment 107 we replaced those coordinates with the donor’s. At $\alpha = 8$ the semantic rate reached 0.40 but included strings such as “Dr ljfjf”. None of the tested strengths produced an exact donor match.

Under greedy decoding, replacing a single state left 28 of 30 responses unchanged (experiments 50 and 70). We switched to sampling at temperature 0.7 to observe variation in the responses. In experiment 73 the embedding score for transformations moved from $-0.49$ to $+0.01$, even as the text became hard to interpret. We consequently began scoring the start of the answer directly and recording repetition.

A similar issue arose when following the answer over time. With one fixed map the cosine fell from 0.905 to 0.209 during decoding (experiment 71). A map trained for each position gave a much flatter profile (experiment 96). The fixed map measures both changes in the representation and its ability to generalise to new positions. Experiments 109 and 110 explored two-dimensional projections of these trajectories.

**Choosing a direction from the fitted map.** Experiment 87 considered the update $W^+(t_b - Wh_a)$, where $W^+$ is the Moore–Penrose pseudoinverse, $t_b$ a donor target and $h_a$ a recipient state. This solves a least-squares problem in the coordinates of the fitted map. The transpose used in the paper instead gives the gradient of the donor–recipient contrast. We report the intervention results for the latter direction.

Table S19: Controls for answer prediction, the choice of layer and intervention position.

| Study | Test | Observation |
| --- | --- | --- |
| 93 | Correct and incorrect responses | For Pythia-1.4B the reference gaps were 0.197 and 0.124. Gaps for the model's own response were 0.266 and 0.260 at 1.4B and 0.261 and 0.237 at 6.9B. |
| 96 | Separate fits at each decoding step | At step zero, Pythia-410M gave 0.155 and Pythia-1.4B gave 0.281. The first stayed level through step 12 and the second stayed level or declined. |
| 50/70 | Replacing one state during greedy decoding | Of 30 responses, 28 were unchanged. The measured shift was about $-0.6$. |
| 73 | Shifts in response embeddings | The score rose from $-0.49$ to $+0.01$, even though some outputs had become incoherent. |
| 71 | A single fit across positions | Cosine fell from 0.905 to 0.209. The decline depended on using the same fit at every step. |
| 100 | First emitted word | Gaps ranged from 0.011 on base Pythia to 0.125–0.129 on instruction-tuned models, compared with 0.143–0.178 for the residual. Removing the contribution of the first word gave 0.171–0.202. Multiword answers gave 0.117–0.133. |
| 101 | Exact matches by answer type | By length, rates were 70%, 37% and 21%. By type, rates were 73%, 34% and 12%. The two similarity groups gave 55% and 57%. |
| 102 | Validation and a second encoder | On TriviaQA with Pythia-1.4B, MiniLM gave 0.135 and MPNet gave 0.191 on the final test set. |
| 103 | Intervention timing on random pairs | Adding the difference only at the last prompt token gave 22–48% semantic preferences. Adding it only at generated positions gave 39–65%. |
| 104 | Six samples per prompt | At temperature 0.7, the gaps for the mean, one draw and the reference were 0.237, 0.137 and 0.094 on Pythia-1.4B and 0.267, 0.149 and 0.086 on Pythia-410M. |
| 105 | Predicting the answer category | For four categories, accuracy was 0.80–0.81 from PEAR and 0.42 from the prompt baseline, against chance of 0.25. The discrimination scores were 0.17 and 0.01. With five categories PEAR gave 0.68–0.74. |
| 106 | Removing 20 directions | The answer survived in 19 of 23 cases (0.83), compared with 0.91 for a random subspace. Removing the directions at every position gave 0.70. |
| 107 | Replacing selected coordinates | No strength gave an exact donor match. The semantic rate of 0.40 at $\alpha = 8$ included incoherent responses. |
| 108 | Matched question templates | Semantic and exact rates were 96–100% and 68–100%, respectively. The random semantic rate was at most 24%. Last-prompt-only steering gave 70–84% and generated positions alone gave at most 24%. |

Table S20: Answer ranking, error prediction and interventions with alternative prompts.

| Study | Test | Observation |
| --- | --- | --- |
| 109/110 | Projections during decoding | Two-dimensional plots of successive answer embeddings helped us examine trajectories. The quantitative tests use the full embeddings. |
| 111 | Full answer bank | MRR and median rank were 0.058 and 72 at 1.4B, 0.065 and 50 at 6.9B, 0.108 and 38 on Llama-8B, 0.107 and 41 on Gemma-9B, and 0.132 and 30 at 27B. Pythia-410M gave 0.026 and 192, close to the baseline. |
| 113 | Error classification | Exploratory AUCs were 0.69–0.82. On instruction-tuned models they were 0.76–0.78 versus 0.59–0.63 for the prompt. For wrong answers, top-five accuracy reached 0.21 and MRR reached 0.13. |
| 114 | Transfer and random splits | TriviaQA and SQuAD gave gaps of 0.082 and 0.087 across tasks. Transfer to MMLU gave 0.01–0.04. Variation across seeds was 0.010–0.014. We excluded fits evaluated on their own training data (about 0.79). |
| 115 | Responses on matched pairs | The shares classified as exact, synonymous, repetitive, retaining the recipient or other were 68/28/0/0/4% on Pythia-1.4B and 97/3/0/0/0% on Gemma-9B. These labels apply only to matched questions. |
| 116 | Next-token projections | At 410M and 1.4B, PEAR gave 0.107 and 0.143, the logit lens 0.020 and 0.040, and the fitted lens near zero. Removing the lens token contribution gave 0.133 and 0.173. |
| 117 | Binding a value in context | On Pythia-1.4B the exact rate fell from 0.80 to 0.333 after excluding repetition and to zero at $\alpha = 2$. Semantic preference reached 1.00. The random rates were 0 and 0.10. Gemma-9B gave at most 7% exact matches. |
| 118 | Counting aliases | Accepting other names left the rates at 0.675 on Gemma-9B and 0.875 on Pythia-1.4B. No response used a different alias. |
| 119 | Choosing freely | Asked to name a colour, Pythia-1.4B gave the target at most 3% of the time and Gemma-9B never did. Stronger additions led to repetition. |
| 120 | Answer length and category | MRR was 0.026–0.132 for linear prediction of content, 0.004–0.012 for the attributes and 0.009–0.014 for the multilayer perceptron. |
| 121 | Selective answering | On Pythia-1.4B the AUCs were 0.691 for the state, 0.659 for first-token confidence, 0.640 for the prompt and 0.734 for state and confidence together. Accuracy rose from 0.227 to 0.333 at 50% coverage. |
| 122 | MMLU options | First-place rates were 0.346 on Gemma-2B and Pythia-1.4B, 0.358 on Gemma-9B and 0.364 on Llama-8B. The prompt gave 0.321 and chance 0.25. Pythia-410M gave 0.219. |
| 123 | Contradictory context | Gemma-9B never used the false fact and Pythia-1.4B did so in only 6% of cases. Too few pairs remained to interpret the 50% change rate. |
| 124 | Uncertainty estimates | On Pythia-1.4B, AUCs were 0.757 for the state, 0.766 for five-sample semantic entropy, 0.733 for the first token, 0.633 for sequence likelihood and 0.523 for self-evaluation. State and entropy together gave 0.787. |

Table S21: Further comparisons using sampled answers, computed results and transplanted states.

| Study | Test | Observation |
| --- | --- | --- |
| 150 | Semantic entropy probes | On Pythia-1.4B the error classifier gave 0.757 AUC. Entropy probes gave 0.712 after the answer and 0.606 before it. Five-sample entropy gave 0.864 in this comparison. On Gemma-9B the pre-generation entropy probe gave 0.778 and the classifier 0.711 with only about 18 errors. |
| 151 | Dimension of the input | Projecting 1,024–4,608 coordinates onto 384 principal components preserved gap and rank. Random projections gave gaps of 0.045–0.086. We tried penalties of 1, 10 and 100. Random-target gaps stayed near zero. |
| 152 | Choice of alternatives | PEAR’s advantage in first-place rate was 0.35–0.42 for random strings and 0.07–0.12 for matched strings. The prompt baseline led by 0.10–0.25 on sampled alternatives. On MMLU, PEAR led by about 0.04. |
| 153 | Drawing multiple answers | We sampled 20 answers per prompt at temperatures 0.7 and 0.8, with 600 prompts on four models. All six greedy responses in a pipeline check agreed. |
| 154 | Observed mean response | Across four models the sampled mean gave median ranks of 26, 6, 3 and 0, compared with 72, 50, 38 and 41 for PEAR. The correlations were 0.42, 0.45, 0.13 and 0.31. The third was inconclusive. |
| 155 | Variation among answers | Predicted dispersion correlated with observed dispersion at 0.57–0.64, compared with 0.36–0.61 for the prompt. On Gemma-9B, error AUC was 0.821 versus 0.780 with supervision (difference interval $[-0.026, 0.112]$). After adjustment the supervised AUC was 0.62–0.67 on base models and 0.569 on Gemma. |
| 156 | Predicting computed answers | Gaps were 0.05–0.11 for sums and 0.13–0.19 for recalled numbers. On Llama the test $R^2$ became positive late in the model (layers 18–24). The two operands alone give $R^2 = 1$ by construction. |
| 157 | Replacing the carrier states | Per-sample donor rates were 76.9% on Llama, 80.4% on Gemma-9B and 15–17% on Pythia-1.4B. One layer gave 29–32% on the instruction-tuned models. Random states gave at most 3.3%. Arithmetic gave 15.4% versus a permutation rate of 1.0%. We corrected a scoring error by rescoring the stored responses. |


\else
\section*{Supplementary material}
The PDF version of this article includes Appendices A--D, the supplementary
tables and the supplementary references on pages 9--19.
\fi
\end{document}